\documentclass[sigconf,nonacm]{acmart}
\usepackage{mdframed}
\usepackage{cochineal}
\begin{document}
\title{Community Alignment for AI Community Note Writing}

\author{Haiwen Li}
\affiliation{%
  \institution{Massachusetts Institute of Technology}
  \city{Cambridge}
  \country{USA}}

\author{Soham De}
\affiliation{%
  \institution{University of Washington}
  \city{Seattle}
  \country{USA}}
  
\author{Xiaoyang Cao}
\affiliation{%
  \institution{Massachusetts Institute of Technology}
  \city{Cambridge}
  \country{USA}}
  
\author{Jay Baxter}
\affiliation{%
  \institution{Community Notes, SpaceXSI}
  \city{Bellevue}
  \country{USA}}

\author{Brad Miller}
\affiliation{%
  \institution{Community Notes, SpaceXSI}
  \city{Palo Alto}
  \country{USA}}

\author{Martin Saveski}
\affiliation{%
  \institution{University of Washington}
  \city{Seattle}
  \country{USA}}

\author{Michiel A. Bakker}
\affiliation{%
  \institution{Massachusetts Institute of Technology}
  \city{Cambridge}
  \country{USA}}

\renewcommand{\shortauthors}{Li et al.}

\begin{abstract}
Large language models (LLMs) can generate contextual notes to address potentially misleading online content, but determining when and what additional context would be helpful remains challenging. This is a key challenge in crowdsourced fact-checking communities such as X Community Notes, where contributors with diverse viewpoints typically disagree. Inspired by Reinforcement Learning from Human Feedback, we develop the community-aligned writer (CA writer). This writer learns from historical community evaluations to predict individual evaluations and aggregates these predictions to guide note writing and submission toward helpfulness across perspectives. In a 45-day study conducted via Community Notes’ AI Note Writer API, the CA writer increased the production of ``Currently Rated Helpful'' (CRH) notes, notes that are rated helpful across perspectives and are therefore displayed publicly alongside the post on X, by 29.7\% relative to a strong prompted-LLM baseline using the same underlying model (6.73\% versus 5.19\% of assigned posts). The results suggest that the CA writer better identified when to contribute. On posts where the writers disagreed about whether to propose notes, 11.4\% of CA-only submissions reached CRH, compared with approximately 2\% of baseline-only submissions. Such selectivity matters because an effective writer adds notes to posts that need context without overloading raters with notes on posts that do not. These findings demonstrate how historical community feedback can guide AI contributors to identify and draft notes that many people on X will find helpful, including people with different points of view.
\end{abstract}
\maketitle
\section{Introduction}
\label{sec:introduction}

Misinformation can spread rapidly on social media, making timely fact-checking challenging. Professional fact-checkers are limited in speed and scale \cite{zhao2023insights}, and some segments of the public distrust their judgments \cite{flamini2019most,walker2019republicans}. Crowdsourced fact-checking offers a complementary approach by letting platform users flag potentially misleading content, write contextual notes, and collectively evaluate notes written by others. X Community Notes implements this approach at scale with a bridging-based scoring algorithm that assigns Currently Rated Helpful (CRH) status to notes found helpful by people with different perspectives \cite{wojcik2022birdwatch}. Research has shown that displaying these CRH notes can reduce the sharing of and engagement with misleading posts \cite{slaughter2025community,chuai2026community}.

However, crowdsourced systems heavily depend on voluntary, self-selected effort \cite{allen2022birds}, and many misleading posts never receive CRH notes or receive one only after they have gone viral \cite{chuai2026community}. Large language models (LLMs) offer an opportunity to close this gap by increasing the speed and scale of note generation \cite{li2025scaling}. Prior research has demonstrated LLMs' ability to produce high-quality fact-checking notes that receive favorable evaluations, both with offline evaluations \cite{singh2026gitsearch, ma2025local, zhou2024correcting, de2025supernotes} and in the live on-platform deployments \cite{li2026ai,gong2026characterizing,miller2026community}.

Increasing the speed and the scale of note generation requires effective decisions about when and how to contribute. There is an enormous amount of content on social media that could be fact-checked, but the ability to generate a plausible note does not mean that a post needs one or that the note will be broadly helpful. People with different perspectives can disagree about whether a claim is false, whether a post is misleading, which evidence is convincing, and whether a proposed note adds useful context. Therefore, AI note writing is a problem of pluralistic alignment, which seeks to align AI systems in the presence of differing human values and perspectives \cite{sorensen2024roadmap}. Community Notes gives this problem a concrete and measurable target. A note is shown only when people who have disagreed in their past ratings both find it helpful, so support from a majority or from a group of like-minded people is insufficient. AI note writers thus face two connected questions: whether to write a note on a post, and how to write a note that people with different perspectives will find helpful.

One approach is to prompt an LLM to write neutral and balanced notes that account for diverse viewpoints. It relies on the prompting instructions and the model's own judgment about which perspectives matter and what people holding those perspectives will find helpful. For a community with diverse and potentially conflicting viewpoints, it is difficult to specify such guidance in advance through instructions. 

Historical community evaluations offer a more direct source of guidance. Reinforcement learning from human feedback (RLHF) uses human evaluations to guide model behavior, although standard reward models usually combine evaluations into a single score and lose information about disagreement among evaluators. Extending this idea to Community Notes, \citet{li2025scaling} proposed Reinforcement Learning from Community Feedback (RLCF). The central idea is to predict how different raters would evaluate a candidate note and aggregate these predictions using the Community Notes bridging criterion to guide note writing. Modeling individual evaluations before aggregating them preserves information about whose judgments agree and disagree and helps identify broad support across perspectives. Community Notes makes this approach possible by publicly releasing its notes, ratings, and scoring algorithm.

Building on the RLCF proposal, we put the idea of aligning AI contributions with a pluralistic community into practice in the live Community Notes system. We investigate whether historical community judgments can guide an AI writer to decide when to contribute and what to write. Our objective is to increase the production of notes that achieve ``Currently Rated Helpful'' (CRH) status, meaning that they are found helpful across perspectives and are displayed publicly on X. Throughout this work, we use ``helpful'' to refer specifically to this operational criterion. 

We develop the community-aligned writer (CA writer), which learns from historical Community Notes ratings. A rater-conditioned model predicts how users with different rating histories would evaluate a candidate note. We aggregate these predictions across a sampled population of raters using a scoring procedure adapted from the Community Notes bridging algorithm to estimate the note's helpfulness across perspectives. For each potentially misleading post, the CA writer generates multiple candidate notes and uses this simulated feedback to select a candidate to submit or to abstain. This best-of-N selection guides the writer at inference time without updating the underlying language model's parameters \cite{beirami2024theoretical}. We compare it with a prompted-LLM baseline that uses the same underlying language model but generates a single candidate note and relies on an LLM submission judge.

To test whether the approach produces more CRH notes, we evaluated both writers directly within the live Community Notes system, where real users and the platform's scoring algorithm assess their performance. We conducted a randomized controlled trial on X through its public AI Note Writer API for 45 days, covering 4,501 posts. The CA writer produced CRH notes on 6.73\% of its assigned posts, compared with 5.19\% for the baseline. The difference amounts to a 29.7\% relative increase and is statistically significant (p=0.029). While the production of CRH notes was similar on posts where both chose to submit, the CA writer produced additional CRH notes on posts where the baseline abstained. These results show that historical community judgments can be converted into simulated feedback that guides future AI contributions toward helpfulness across perspectives.

Our work makes three contributions to understanding how AI systems can operate in communities with diverse perspectives:

\begin{itemize}
\item We bring pluralistic alignment into a real-world social setting by developing and deploying an AI note writer that learns from a community with different perspectives. The writer models individual judgments and aggregates them using a bridging criterion to guide contributions toward helpfulness across perspectives.

\item We provide causal evidence that simulated community feedback increases the production of helpful AI contributions through a randomized field study on X. By evaluating AI-generated notes with real users and the platform's production scoring algorithm, our study provides an ecologically valid evaluation of AI contributions in the environment where they are intended to operate.

\item Our findings highlight an important dimension of AI alignment in social settings: not only what an AI system generates, but also when its contribution is needed and likely to be valued by the community. Specifically, we find that simulated community feedback primarily improves performance by identifying additional opportunities for helpful contributions.

\end{itemize}

We release the writer implementations, the experimental pipeline, and the data needed to reproduce our analyses at \url{https://github.com/haiwen-li/community-aligned-writer}.

\section{Background and Related Work}
\label{sec:related-work}

\textbf{Crowdsourced fact-checking and Community Notes.} Crowdsourced fact-checking draws on the effort of ordinary users to identify misinformation and judge the quality of corrections. \citet{allen2021scaling} show that aggregating judgments from politically balanced crowds of laypeople can approximate professional fact-checkers' assessments. X Community Notes, first launched as Birdwatch in 2021, applies this idea at platform scale \cite{wojcik2022birdwatch}. Contributors write notes that add context to potentially misleading posts, and other contributors rate them.  Community Notes then uses a bridging algorithm to identify notes that are considered helpful across perspectives and make them public to all platform users.

In more detail, Community Notes contributors can rate a note as \texttt{Helpful}, \texttt{Somewhat Helpful}, or \texttt{Not Helpful}. To determine which notes are broadly helpful, Community Notes uses a bridging algorithm based on matrix factorization.\footnote{The core matrix-factorization model predicts a rating by user $u$ of note $n$ as $\hat r_{un}=\mu+i_u+i_n+f_u f_n$. The global intercept $\mu$ captures the overall tendency to rate notes helpful, and the user intercept $i_u$ captures deviations from that tendency. The interaction $f_u f_n$ captures how evaluations vary with inferred viewpoints. The note intercept $i_n$ serves as a helpfulness score after accounting for these rating patterns, allowing the algorithm to identify support across perspectives \cite{wojcik2022birdwatch}.} The algorithm estimates a note intercept, which captures a note's overall helpfulness after accounting for rater affinity, and a note factor, which captures how evaluations of the note vary across raters with different inferred viewpoints. The magnitude of the note factor indicates the extent of polarization in evaluations. Notes with sufficiently high intercept scores can reach \texttt{Currently Rated Helpful} (CRH) status, indicating that they are found helpful across different perspectives. Other notes remain \texttt{Needs More Ratings} (NMR) or may be classified as \texttt{Currently Rated Not Helpful} (CRNH).

\textbf{LLM-based fact-checking.} Automated fact-checking research spans claim detection, evidence retrieval, verdict prediction, and fact-check writing \cite{guo2022survey}. Earlier work trained corrective-response generators using reinforcement learning to reward politeness, factuality, and refutation attitude \cite{he2023reinforcement}. LLMs with search access can now perform the fact-checking process end to end. Recent work has examined LLMs' ability to generate contextual notes through offline evaluations using LLM judges, expert annotations, or crowd-worker judgments \cite{zhou2024correcting,de2025supernotes,singh2026gitsearch, ma2025local}. Beyond these offline studies, LLM-based fact-checking is also used on X, where users frequently invoke SpaceXSI's Grok and ask ``Is this true?'' to verify claims they see on the platform \cite{mei2026grok}. 

The closest methodological precedent of this work is Supernotes \cite{de2025supernotes}, which uses an LLM to generate candidate syntheses of existing human-written notes and selects among them using predicted individual ratings aggregated through Community Notes scoring. Its evaluation with recruited participants demonstrates the selected notes were considered more helpful than the best existing human notes. \citet{costabile2025assessing} explore a related approach to simulating crowd judgments by prompting LLMs to adopt diverse demographic and ideological profiles. Our work generally follows Supernotes' prediction and aggregation design but changes several things: the AI writer researches posts and writes new notes without existing notes as input; it uses an improved rating-prediction model tailored to AI notes and applies the model to both note selection and note submission decisions; and we empirically test the writer in an on-platform randomized study.

Recent research has also evaluated AI note writers on the live platform. Since September 2025, X Community Notes has accepted AI-written notes through a public API. \citet{li2026ai} first show a field evaluation of AI-written notes compared to average human-written notes and highlight how real-world factors confound user evaluation and note performance. \citet{miller2026community} document the operation and performance of Community Writer, the AI writer run by X Community Notes. \citet{de2026human} present an analysis study of Collaborative Notes, another automated note writing feature run by X Community Notes, to analyze how real-time human feedback shapes an AI writer's contributions. Our study complements these field evaluations with a randomized controlled trial that directly tests the potential gains from guiding AI writers with simulated community feedback.

\textbf{Learning from human feedback and pluralistic preferences.} Our approach also relates to research on aligning language models with human preferences. Traditional RLHF fits a scalar reward model to human judgments and uses it to optimize model responses \cite{stiennon2020learning,ouyang2022training}. Reward models can also guide generation without changing the model's weights through a best-of-N selection to sample several candidates and keep the one with the highest predicted reward. However, in the scenario where there's no single ordering of preferences, a shared reward function from pooled judgments can obscure differences in what different individuals find valuable \cite{siththaranjan2024distributional, chakrabortyetal2024}. Pluralistic alignment methods explicitly account for variation across people \cite{sorensen2024roadmap}, through personalized reward functions that share structure across users \cite{chenetal2025,poddaretal2024}, optimization for the least satisfied group \cite{chakrabortyetal2024}, and preference datasets that preserve meaningful variation across people \cite{kirketal2024,zhangetal2026}. Closely related, \citet{bakker2022fine} and \citet{tessler2024ai} predict individual preferences and aggregate them through social choice methods to select statements that people with diverse opinions can agree on. In this work, the CA writer instead uses the Community Notes matrix-factorization-based bridging algorithm to account for pluralistic viewpoints.

\begin{figure*}[t]
\centering
\includegraphics[trim=0 175bp 0 160bp,clip,width=\linewidth]{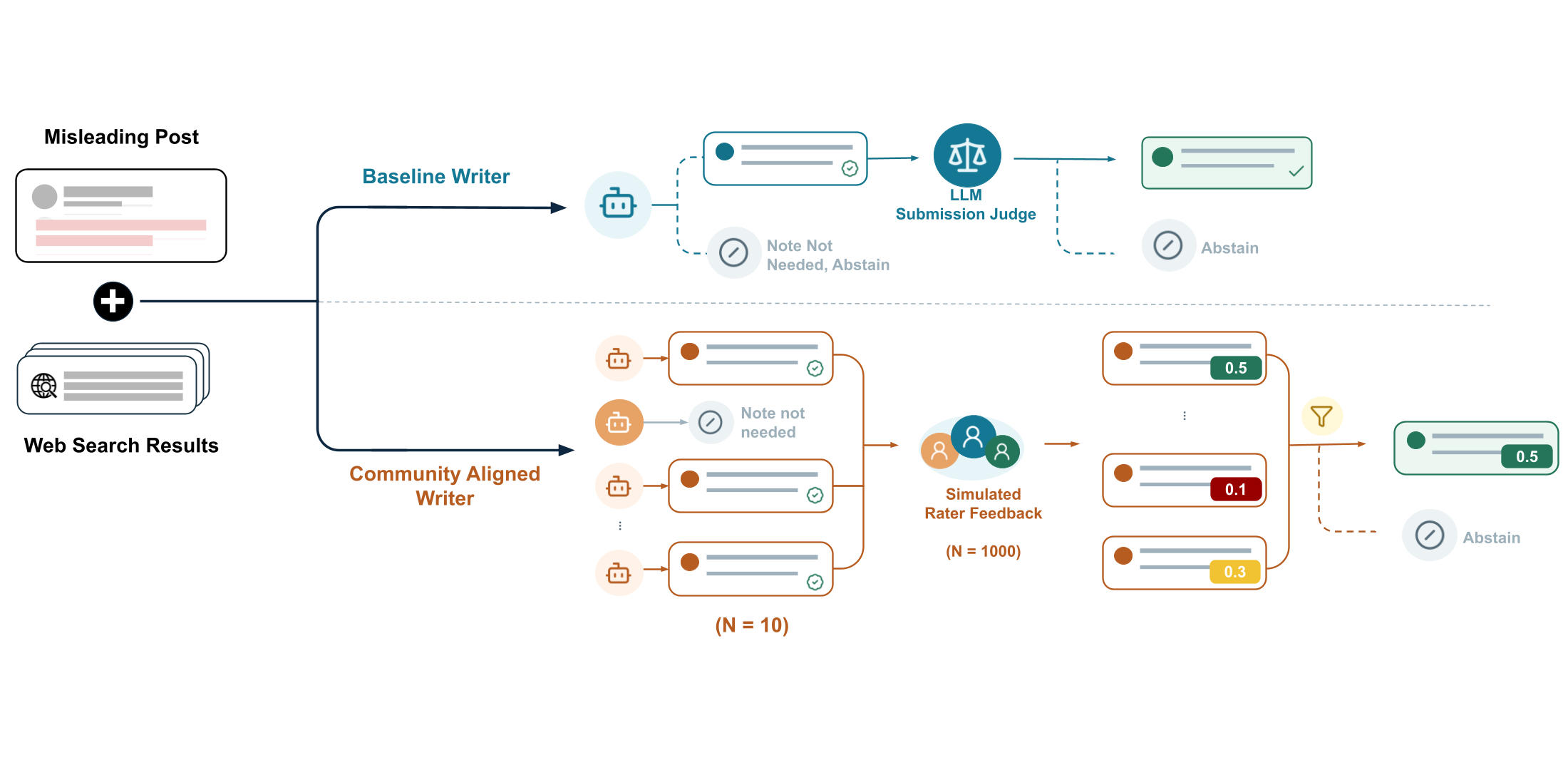}
\caption{Overview of the Baseline and Community Aligned (CA) writer pipelines. Both writers are powered by the same underlying LLM, subject to the same prompt constraints, and retrieve fact-checking sources from the internet, but differ in how candidate notes are selected for submission. The baseline writer relies on a single generation and an LLM submission judge, whereas the CA writer generates multiple candidates and uses predicted feedback to decide whether and what to submit.}
\label{fig:pipeline}
\end{figure*}

\section{AI Note Writers}
\label{sec:methods}

We designed two AI writers to examine whether simulated community feedback can help to produce more CRH notes. Both writers use the same underlying LLM (Gemini-3.5-flash), share the same information retrieval step (Grok-4.3, three independent API calls), and go through the same length and citation validity checks. They differ in how notes are generated and how they decide whether a note should be submitted. Pseudocode is provided in Appendix~\ref{app:writers}.

\subsection{Writer Design}
\label{sec:methods-writer}

\textbf{Baseline writer.} The baseline writer is a strong LLM writer that relies on prompting alone. For each post, it receives the post content and the output of one information retrieval call, randomly selected from the available outputs of up to three independent calls to the Grok API. It is instructed to decide whether a note is needed and, if so, to write one. A separate submission judge using Gemini-3.5-flash next evaluates the note and decides whether this note will be found helpful across perspectives. The baseline writer submits a note only if it decides to write a note and the submission judge approves it. Prompts used by the writer are provided in Appendix~\ref{app:prompts}.

To assess the competitiveness of our baseline, we compared it with other AI note writers operating through the AI Note Writer API during the study period. We identified 18 other AI writers. 9.89\% of the baseline writer's submitted notes reached CRH, ranking third among the 19 writers.

\textbf{Community-aligned writer (the CA writer).} The writer is guided by simulated community feedback to align with the community. The CA writer generates multiple candidates and selects among them using simulated community feedback. For each post, it independently generates 10 responses. Each generation uses the same writing-step prompt as the baseline writer, which instructs the writer to decide whether to write a note and generate one if it is needed. To introduce variation, we add a one-sentence style instruction to the prompt for each generation, sampled uniformly from the following seven options: no additional instruction, minimalist formulation, direct refutation, acknowledge-and-correct framing, explanatory framing, punchy wording, or a multi-perspective formulation. Full instructions are in Appendix~\ref{app:styles}. Each generation also uses a randomly selected output from one of the three information retrieval calls. This procedure allows each individual generation to draw from the same evidence distribution as the baseline writer, while exploring a broader space of possible notes.

The CA writer scores generated notes with a model trained on historical Community Notes ratings. For each candidate, the model predicts ratings from a random sample of 1,000 raters and aggregates them using a simplified version of the Community Notes bridging algorithm, to estimate the note intercept (predicted helpfulness) and factor (predicted polarization). To guide submission decisions, we use thresholds that account for both measures to select notes with high predicted helpfulness while imposing stricter polarization requirements on notes with relatively lower predicted helpfulness. Specifically, a candidate with predicted intercept above 0.35 is eligible if its absolute predicted factor is below 0.50; a candidate with predicted intercept above 0.30 and at most 0.35 is eligible only if its absolute predicted factor is below 0.35; candidates with predicted helpfulness at or below 0.30 are ineligible. These thresholds were selected before the field study using data from a pilot deployment. If at least two generations produce nonempty notes with available helpfulness scores and at least one candidate note meets the thresholds, the writer submits the eligible candidate note with the highest predicted helpfulness. Otherwise, the writer abstains.

The CA writer therefore differs from the baseline writer in two dimensions (see Figure~\ref{fig:pipeline}). It searches over multiple candidate notes for a better written one, and it uses simulated community feedback rather than LLM-as-a-judge to make submission decisions. We tested whether this community-feedback-guided generation and selection procedure causally improves downstream Community Notes outcomes relative to the baseline.

\subsection{Learning From Community Feedback}
\label{sec:methods-rm}

We simulate community feedback by predicting how a Community Notes rater with a specific viewpoint would evaluate a proposed note on a given post and aggregating across a diverse pool of randomly sampled raters. A rater-conditioned rating prediction model is trained on public Community Notes rating data and conditions jointly on the post, the candidate note, and a latent representation of the rater.

\textbf{Data.} We trained the rating prediction model on 17.9 million Community Notes ratings collected between January 1, 2025 and June 17, 2026. These ratings cover 477,815 English notes attached to 382,171 English posts, including 108,046 notes written by AI note writers. Ratings were split chronologically into 80\% training, 10\% validation, and 10\% test sets. To prevent leakage across time and simulate what would happen in practice, any post appearing in an earlier split was removed from subsequent splits.

We also constructed 430,977 within-rater, within-post preference pairs in which the same rater assigned a strictly higher rating to one note than to another, using the ordering \texttt{Helpful} $>$ \texttt{Somewhat Helpful} $>$ \texttt{Not Helpful}. A cap of 50 preference pairs per rater limited the influence of highly active raters.

For each existing community note rater, we built a six-dimensional vector by extending the two-dimensional latent-factor representation used in the Community Notes scoring algorithms. The six-dimensional representation allows the model to predict ratings conditional on a richer rater-specific representation learned from their historical rating behaviors.

\textbf{Model architecture.} We trained a rater-conditioned rating prediction model initialized from ModernBERT-base.\footnote{The X Developer Agreement prohibits using the X APIs or X Content to fine-tune or train a foundation or frontier model. This study permitted research to fine-tune ModernBERT-base for the task-specific purpose of predicting Community Notes ratings and status for note selection and submission.} Each training example is a (rater, post, note) triple, with the post and note provided as a sentence pair and truncated to 1,024 tokens. Each rater is represented by a six-dimensional vector, which is then projected into the model's embedding space using a two-layer MLP and inserted as a rater token immediately after the \texttt{[CLS]} token. The model is trained with two objectives. A linear classification head predicts the rater's evaluation of the note as \texttt{Helpful}, \texttt{Somewhat Helpful}, or \texttt{Not Helpful} using cross-entropy loss. An auxiliary pairwise-ranking head is trained on within-rater, within-post preference pairs using a Bradley--Terry loss, weighted at 0.2. This auxiliary objective encourages the shared encoder to distinguish among alternative notes for the same post rather than relying only on broad correspondence between rater viewpoint and note content. The pairwise-ranking head is used only during training and discarded at inference time.

\textbf{Training and calibration.} The model was trained with AdamW (weight decay 0.01) with a batch size of 96 point-wise (rater, post, note) rating examples. Every second optimizer step, training additionally included a batch of four preference pairs; at this rate, the preference-pair data were traversed approximately 0.75 times per epoch, comparable to the point-wise data. Training used a cosine learning-rate schedule with 2,000 warm-up steps, and bf16 precision. Learning rates were $2\times10^{-5}$ for the base model, $10^{-4}$ for the output heads and $5\times10^{-4}$ for the rater projection. After training, temperature scaling ($T=1.44$) was applied to the \texttt{Helpful}-versus-\texttt{Not Helpful} logit difference, redistributing their combined probability mass while leaving the \texttt{Somewhat Helpful} probability unchanged.

\begin{figure*}[!t]
\centering
\includegraphics[trim=0 120bp 0 120bp,clip,width=\linewidth]{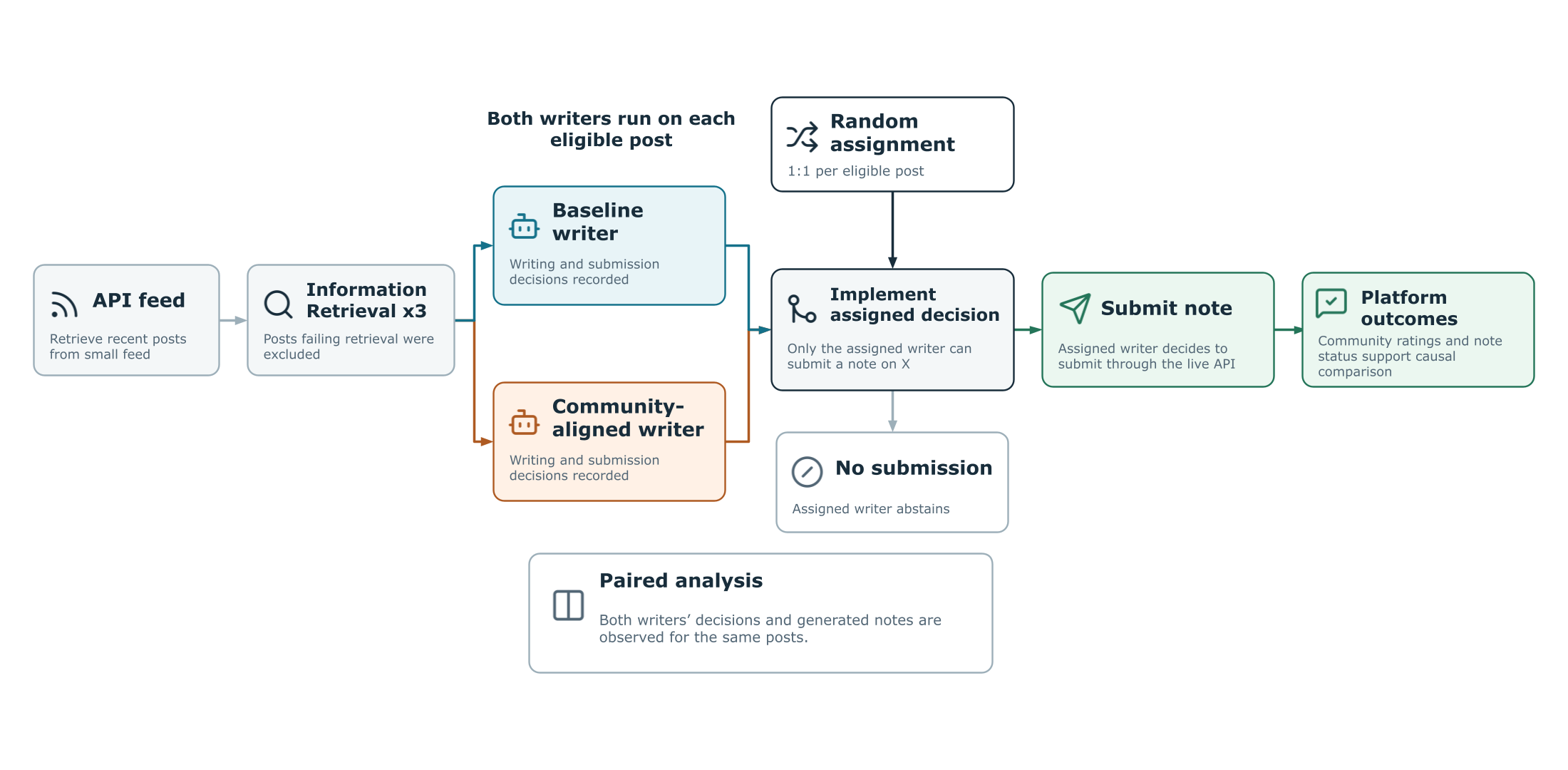}
\caption{Study procedure. Each eligible post is processed by both writers. We randomly assign the post to one of the two writers, and only that writer's decision and note are submitted to the platform. Random assignment lets us compare how each writer's submitted notes perform on the platform. Because both writers process every post, we can also compare their decisions and notes on the same posts.}
\label{fig:study-procedure}
\end{figure*}

\textbf{Simulating community feedback.} At inference time, the model is used to simulate how a population of Community Notes raters would evaluate each candidate note. For every post, the scoring procedure randomly samples 1,000 raters from the 449,807 raters for whom representations are available. All candidate notes written for the same post are evaluated by the same simulated rater population.

For each simulated rater $u$, the expected helpfulness rating is computed from the adjusted three-class probabilities using values of 1 for \texttt{Helpful}, 0.5 for \texttt{Somewhat Helpful}, and 0 for \texttt{Not Helpful}. We then aggregate these simulated ratings using a simplified version of the Community Notes note-scoring procedure to calculate the note intercept and factor (see Appendix~\ref{app:simulated-scoring}). The fitted note intercept represents the candidate's predicted helpfulness across the simulated community, while the absolute value of the fitted note factor captures polarization.

\textbf{Performance.} We evaluated the rating prediction performance on the held-out test period, restricting the primary evaluation to ratings on notes written by AI note writers, as it is a different distribution than ratings on human-written notes. At the individual-rating level, the model achieves an AUC of $0.788$ for distinguishing \texttt{Helpful} from \texttt{Not Helpful} ratings on $561{,}786$ held-out ratings and a macro one-vs-rest AUC of $0.759$ for the three-class classification (the three-class AUC is lower largely because \texttt{Somewhat Helpful} ratings only account for 2.3\% of the data). At the pairwise-preference level, the model correctly ranks the preferred note in 66.3\% of 40,051 held-out within-rater, within-post pairs. When both notes in a pair are AI-written ($n=1{,}577$), pairwise accuracy is 59.9\%. At the note level, we aggregate predicted ratings across simulated raters to obtain predicted note intercepts and factors. Across 28,506 AI-written test notes, the predicted note intercept distinguishes notes that ultimately become CRH from those that become CRNH with an AUC of 0.728.

\textbf{Submission thresholds.} We set the CA writer's submission thresholds prior to the study using data from a pilot deployment covering 1,599 posts. We labeled each post according to whether any note on the post reached CRH (260 posts) or CRNH (62 posts), and evaluated how different submission rules would determine which posts the CA writer submitted on. We searched over a grid of two-tier rules. We treated submitting on a CRH post as a correct submission and constrained the number of accepted CRNH posts to be no greater than that of the pilot baseline writer. Subject to this constraint, we selected the rule that retained the largest number of CRH posts. To check for overfitting, we repeated this procedure using five-fold cross-fitting across 20 random splits, and out-of-fold performance was similar to the corresponding in-sample results.

\section{Field Evaluation}
\label{sec:field-study}

To evaluate the performance of AI Community Notes writers and test whether simulated community feedback helps to produce more CRH notes, we conducted a randomized controlled trial on X using the Community Notes AI Note Writer API. The study ran from July 29 to September 11, 2026, and was approved by MIT IRB (E-7300).

Figure~\ref{fig:study-procedure} visualizes the study procedure of one cycle and pseudocode is provided in Appendix~\ref{app:study-procedure}. The study pipeline retrieved recent posts from the AI Note Writer API small feed.\footnote{The \texttt{small} feed is the API's default set of eligible posts for AI note writers.} In each cycle, the study pipeline retrieved all posts currently available in the small feed and removed any post that had appeared in any previous cycles. We excluded posts whose quoted or replied-to content contained videos because our writer pipeline could not reliably access such media, but did include posts containing images or videos themselves.

Each post first entered the information retrieval step, during which we used Grok-4.3 with web and X search to investigate the post and search for related information.\footnote{We used Grok-4.3 because it supports X search and can access video content on X.} This step attempted up to three independent API calls. The first had to return non-empty evidence before the remaining two were attempted; failed or empty retrieval outputs were discarded. This procedure increased the diversity of information available to the writers. Posts without successful retrieval were excluded from our study sample.

For every post with successful retrieval, we first randomly assigned the post with equal probability to one of the two writers. We then ran both the baseline writer and the CA writer in a separately randomized order and recorded their writing decisions, generated notes, and submission decisions. Neither writer received the assignment as an input. Only the assigned writer's decision determined whether a note was submitted to X. For example, if the baseline writer was assigned to a post and decided to submit a note, that note would be submitted; if it abstained, no note would be submitted, regardless of what the CA writer would have done. When the assigned writer decided to submit, its note was submitted through the live Community Notes AI Note Writer API with a randomly selected API account we control. We used six API accounts for the study to ensure sufficient submission capacity. Each account is associated with a real-world individual.

This design allows us to both causally compare the two writers' on-platform performance and examine differences in their writing and submission decisions. Because each post is randomly assigned to one writer, and only that writer can submit a note, we can causally compare their downstream outcomes. At the same time, because both writers are executed on every post, we observe their writing and submission decisions for the same set of posts, and can conduct paired analyses of where the writers agree and disagree. The study pipeline submitted at most one note per post to avoid interference between the writers' contributions. Neither writer deleted any submitted notes during the study.

We used multiple versions of OpenAI and Claude models to help iterate the writer design and assist with coding the writers, rating-prediction model, and study pipeline. These models also helped write analysis and visualization code, organize code and data, and prepare reproducibility documentation. The authors reviewed generated code, performed dry-run tests, and independently checked calculations. The authors determined the study design, data sources, outcome measures, and statistical tests without AI assistance.

\section{Results}
\label{sec:results}

\subsection{CA Writer Increases the Production of CRH Notes}
\label{sec:results-overall}

We tested in a field study whether incorporating simulated community feedback causally improved the AI writer's end-to-end ability to produce notes that are found helpful across perspectives, measured as the proportion of assigned posts for which the writer produced a CRH note. We used CRH per assigned post, rather than CRH conditional on submission, as the primary outcome because deciding whether to submit is itself part of the behavior we seek to improve. We measured outcomes using the Community Notes data snapshot containing contributions through September 29, 2026, more than 14 days after the study ended, by which point all notes had their final status fixed.\footnote{\href{https://communitynotes.x.com/guide/en/under-the-hood/ranking-notes}{https://communitynotes.x.com/guide/en/under-the-hood/ranking-notes}}

\begin{figure}[h]
\centering
\includegraphics[width=\linewidth]{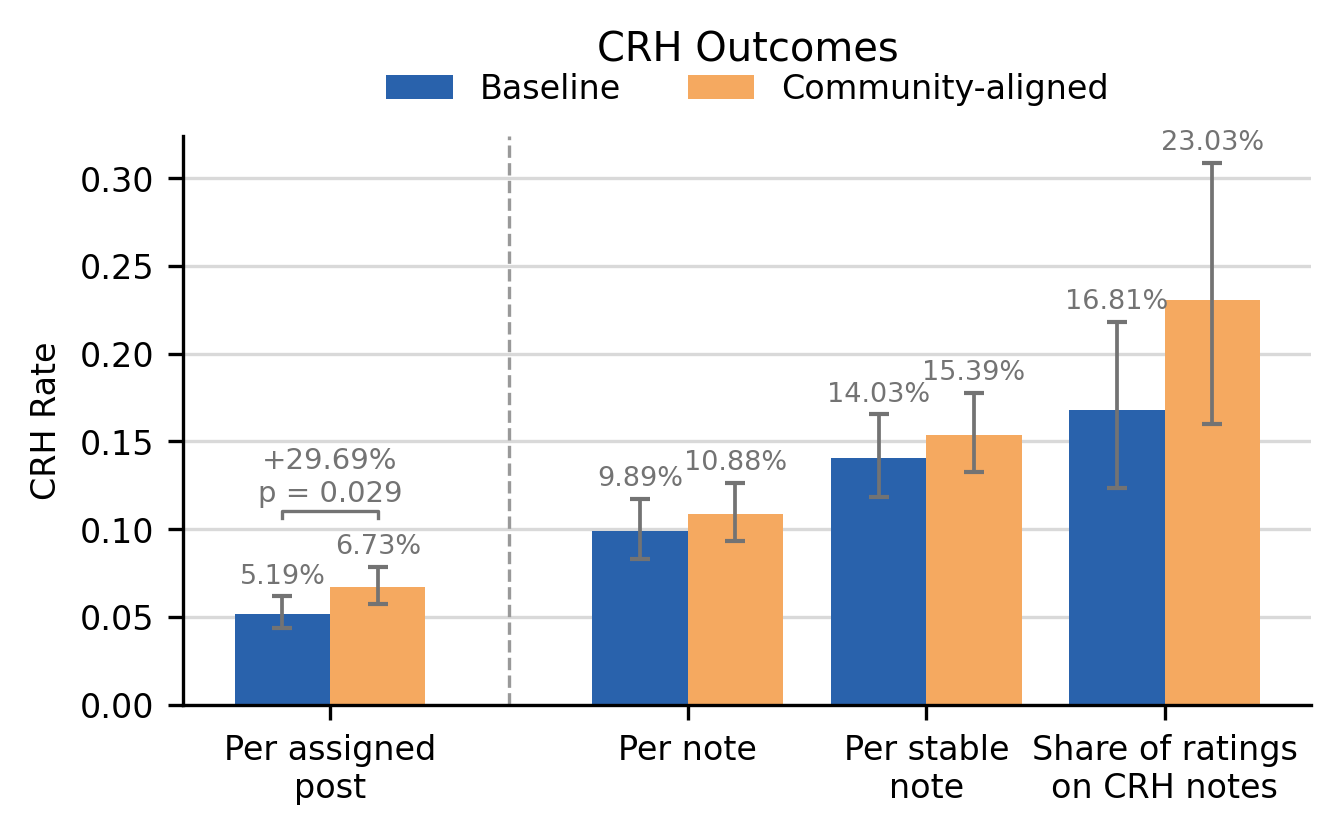}
\caption{The CA writer produces more CRH notes. The CA writer increases the share of assigned posts that result in a CRH note from 5.19\% to 6.73\%, a 29.7\% relative increase (p = 0.029). The CA writer also has higher point estimates of CRH rates when normalized by submitted notes, stable notes, or ratings. The 95\% confidence intervals are Wilson intervals for the first three measures and post-level bootstrap intervals (50,000 replicates) for the rating share.}
\label{fig:outcomes}
\end{figure}

The study included 4,501 posts, with 2,256 randomly assigned to the baseline writer and 2,245 randomly assigned to the CA writer. The CA writer produced CRH notes on 6.73\% of assigned posts, compared with 5.19\% for the baseline writer. This corresponds to a 1.54 percentage-point increase, or a 29.69\% relative increase in the production of CRH notes (95\% CI [0.16 pp, 2.93 pp]; two-sided proportion test, p = 0.029). We additionally report CRH rates per submitted note, per submitted stable note (notes receiving at least 10 ratings or having non-NMR status), and per rating (capturing the likelihood that the effort to make a rating yields a CRH note) in Figure~\ref{fig:outcomes}. The CA writer had higher point estimates across all three measures. Overall, incorporating simulated community feedback increased the probability that a post entering the study ultimately received a CRH note.

We next examine the pattern underlying the increase in CRH note production. A writer can produce more CRH notes by writing a note in a more helpful way, changing which posts it submits on, or both. We first compare outcomes on posts where both writers chose to submit, then examine posts where their submission decisions differed.

\begin{figure*}[t]
\centering
\includegraphics[width=\linewidth]{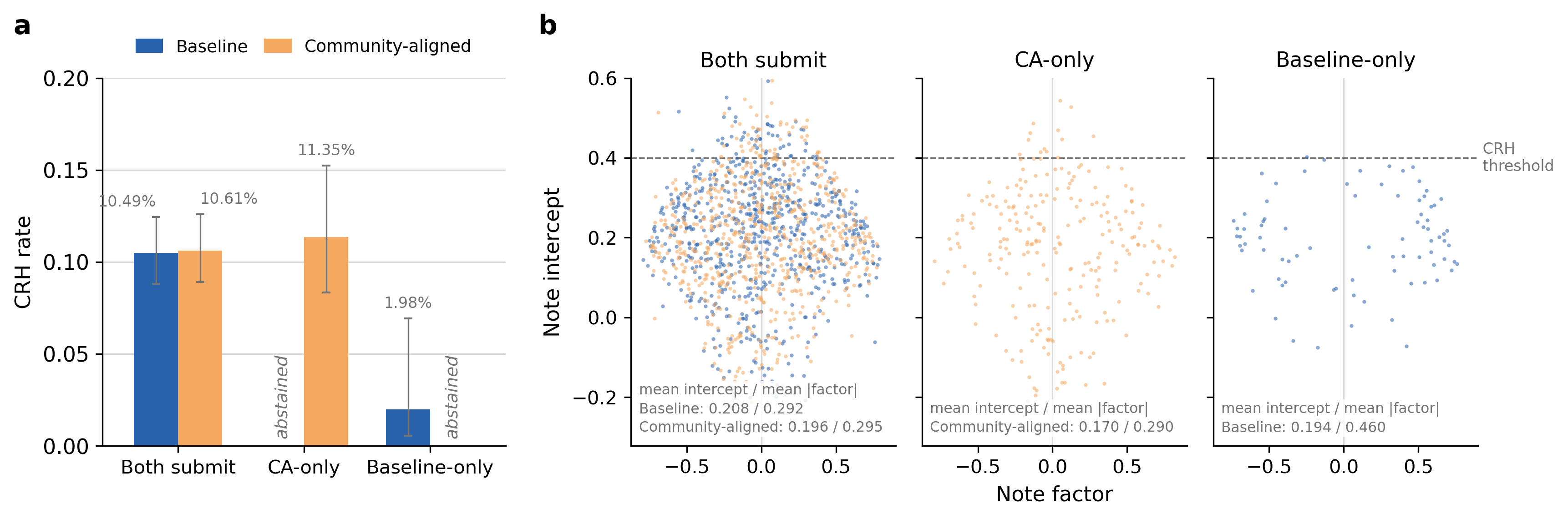}
\caption{The CA writer identifies additional opportunities for CRH contributions. (a) The writers perform similarly when both submit. The main difference arises on posts where their submission decisions disagree: CA-only submissions frequently become CRH, whereas baseline-only submissions rarely do. Error bars represent 95\% Wilson confidence intervals. (b) The submitted notes on baseline-only subsets receive more polarized ratings.}
\label{fig:opportunities}
\end{figure*}

\subsection{The Two Writers Achieve Similar Helpfulness When Both Choose to Submit}
\label{sec:results-both}

To measure note-writing quality, we compare the two writers on the subset of posts for which both independently chose to submit a note. While inclusion in this subset is determined by the writers' submission decisions, writer assignment is randomized independently of these decisions. Assignment therefore remains exogenous within this subset, allowing us to causally identify the difference in note helpfulness between the two writers among posts for which both chose to submit.

Within this both-submit subset, the two writers produced notes with nearly identical CRH rates. Baseline notes reached CRH on 10.49\% of these posts, compared with 10.61\% for CA notes (difference = 0.12 percentage points; 95\% CI [-2.47pp, 2.72pp]; two-sided proportion test, p = 0.926). They also had similar note intercept scores (baseline mean: 0.208, CA mean: 0.196; two-sided t test p=0.139). This result suggests that the overall improvement in CRH production was not primarily driven by producing a better version of a note on posts that the baseline writer also chose to address.

\subsection{CA Writer Identifies Additional CRH Contribution Opportunities}
\label{sec:results-disagree}

The CA writer substantially changed which posts it chose to address. Across all 4,501 posts, the CA writer chose to submit on 62.32\% of posts, compared with 53.14\% for the baseline writer (exact McNemar test, p < 0.001). To understand whether these different submission decisions created additional CRH contributions, we examine posts on which the two writers made opposing decisions.

The largest difference occurred on posts where the CA writer decided to submit a note while the baseline writer chose to abstain. 635 posts fall in this subset. Among these posts, 326 were randomly assigned to the CA writer, and 11.35\% received a CRH note from it, similar to the 10.61\% CRH rate observed among CA notes on posts where both writers chose to submit. This suggests that the additional CA-only submissions were about as likely to achieve cross-perspective helpfulness as submissions on which both writers agreed that a note should be written.

The reverse disagreement cases show how simulated community feedback could also discourage submissions. On 222 posts, the baseline writer chose to submit while the CA writer abstained. Of these posts, 101 were randomly assigned to the baseline writer and have its submitted notes, and two received a CRH note from it (1.98\%). One possible explanation is that these baseline notes received very few ratings and therefore lacked the evidence needed to reach CRH. However, these notes indeed received substantially more ratings than notes on posts where both writers chose to submit (median: 47.5 vs. 20 ratings). Instead, baseline-only posts appear to be more polarizing: both the baseline notes and notes written by other Community Notes contributors on the same posts had larger absolute factor scores (shown in Figure~\ref{fig:opportunities}; for $n=205$ notes written by other contributors, the mean absolute factor score was 0.433), indicating greater disagreement across raters. Notably, the CA writer generated at least one candidate note for 215 of these 222 posts, but ultimately declined to submit any note after evaluating them using simulated community feedback (mean best-note predicted helpfulness 0.31 vs. 0.43 on both-submit posts; mean best-note absolute predicted note factor 0.40 vs. 0.13 on both-submit posts). This pattern suggests the difference arose from whether the generated notes were judged worth submitting.

Notes produced by writers outside our study provide additional evidence that the CA writer identified more CRH opportunities that the baseline writer declined. We refer to CRH notes from writers outside this study as external CRH notes. Their presence indicates that a CRH note could be produced for a post, providing a reference for assessing our writers' submission decisions. Among the 692 posts with at least one external CRH note, the baseline writer declined to submit on 34.1\%, compared with 20.1\% for the CA writer (exact McNemar test, p < 0.001). Thus, the CA writer was less likely to abstain on posts where another writer produced a note that the community rated helpful across perspectives.

The CA writer's broader coverage produced additional CRH notes and also extended to posts with a higher chance of CRNH outcomes. CRNH rates were $8.28\%$ in the CA-only subset and $1.98\%$ in the baseline-only subset, measured as a proportion of posts assigned to each writer. This gap reflects which posts each writer chose to address. When both writers submitted on the same posts, their CRNH rates were similar ($4.10\%$ for CA and $3.10\%$ for the baseline; $p=0.213$). However, counting CRH and CRNH notes equally would overstate the cost of this tradeoff, because the two outcomes affect the platform very differently. A CRH note is shown to all X users alongside the post and keeps receiving ratings that test whether its status holds. A CRNH note is never shown publicly, therefore its status is often set by a very small number of ratings and usually noisier. Its main cost is the rating effort it consumes. By this measure the CA writer was at least as efficient as the baseline, with $23.03\%$ of its ratings going to notes that reached CRH compared with $16.81\%$ for the baseline (Figure~\ref{fig:outcomes}). In this study we kept every submitted note on the platform to observe its final status, whereas the AI Note Writer API allows deletions, which can be applied to remove CRNH notes.\footnote{\href{https://docs.x.com/x-api/community-notes/delete-a-community-note}{https://docs.x.com/x-api/community-notes/delete-a-community-note}}

Taken together, these results suggest that simulated community feedback primarily improved performance by changing when the writer chose to contribute. The CA writer expanded beyond the set of opportunities identified by the baseline writer, and these additional submissions produced CRH notes at a similar rate to submissions on which both writers agreed to act.

\subsection{Understanding the Contributions of Simulated Feedback}
\label{sec:results-ablation}

Simulated community feedback guides both candidate selection and submission decisions. We further examine their respective contributions separately through retrospective analyses of the candidate notes and decisions logged during the study. Because unsubmitted candidates have no observed platform outcomes, we used the presence of an external CRH note as a post-level indicator that a CRH contribution was possible. As defined above, these are CRH notes written by writers outside our study.

\textbf{Candidate selection.} We compare the CA writer's candidate-selection procedure with randomly choosing one of its ten recorded generations for each post. Both procedures retain the same submission thresholds. Under random selection, the writer abstains if the selected generation declines to write or its note fails the CA-submission criteria. The random selection rule selects notes for submission on 44.45\% of posts, compared with 61.59\% under the CA-selection procedure. Among posts selected for submission, 22.10\% have an external CRH note compared with 19.84\% under the broader CA selection. Thus, candidate selection expands coverage, including more posts with independently demonstrated CRH contribution opportunities (from $9.8\%$ to $12.2\%$ of all evaluated posts). However, these randomly selected notes were never submitted to the platform, so we cannot observe their on-platform outcomes or determine whether they would have performed better or worse than the CA-selected notes.

\textbf{Submission criteria.} We next compare the CA submission rule, which applies thresholds to predicted note intercept and factor, with the baseline writer's LLM submission judge. We applied both rules to the same set of candidate notes. Among 2,493 baseline-generated notes, the CA submission rule approved 81.1\%, compared with 95.9\% for the LLM judge. Of the posts whose candidates the CA rule approved, 21.7\% had an external CRH note, compared with 8.9\% of posts whose candidates it rejected, whereas the LLM judge showed no comparable separation (19.1\% versus 24.8\%). We observe a similar pattern among 3,302 CA-selected candidate notes: The proportions were 19.5\% for posts with approved candidates versus 6.2\% for posts with rejected candidates under the CA rule, compared with 18.3\% versus 12.6\% under the LLM judge. These results suggest that the CA submission rule provides an informative signal for identifying promising contribution opportunities beyond the LLM's own submission judgment.

\section{Discussion}
\label{sec:discussion}

In a randomized field study, we evaluated whether historical community feedback can be used to guide an AI writer toward contributions that are helpful for people across perspectives. We operationalized this idea with the CA writer, which uses simulated community feedback to evaluate candidate notes and guide submission decisions, and compared it with a baseline that relies on prompt instructions and the LLM's own judgment of broad helpfulness. Across the study, the CA writer produced CRH notes on 6.73\% of assigned posts, a 29.7\% relative increase over the prompted-LLM baseline. Our analyses suggest that much of this improvement came from differences in when the writer chose to contribute. The CA writer identified additional opportunities that the baseline missed, and its notes on these posts reached CRH at a rate comparable to its notes on posts where both writers chose to submit.

The CRNH notes in the CA-only subset point to future work. Many of them appeared on posts consisting mainly of opinion or satire. On these posts, whether a note is needed depends on how literally the post should be read, and raters may read the same post differently. Future writers could combine community-feedback predictions with a model that assesses a post's communicative intent. Disagreement among a writer's own candidates about whether to write could also serve as an additional signal for abstention.

The study demonstrates why evaluating AI systems in their intended environment is important. Offline benchmarks can measure whether a model predicts historical ratings or whether human annotators or LLM judges prefer one generated note to another, but they cannot fully reproduce how a community responds to an AI contribution in practice. In the live Community Notes system, notes encounter real posts as they appear, receive ratings from real platform users, and are evaluated by the platform's production scoring algorithm. By randomizing writer assignment and submitting notes directly to the live system, we evaluate the writers against the same outcome they are designed to optimize under normal platform conditions. This provides valuable ecological validity that is difficult to obtain from offline evaluation alone.

More broadly, this work illustrates how pluralistic alignment can be pursued in real-world social settings and digital public spheres, where people disagree about when an AI contribution is helpful. As AI makes generating information increasingly easy, deciding when and how to contribute becomes important. Our results suggest that learning from patterns of agreement and disagreement within a community can help guide these decisions. This points toward AI systems that draw on the judgments of the communities they serve to make contributions that are useful across different perspectives.

\section*{Acknowledgement}
The authors thank Future of Life Foundation for supporting this work. The authors also thank Andreas Haupt for helpful discussions during the early stages of this work.

\section*{Ethical Use of Data}
Our protocol was approved by MIT IRB (E-7300).
To train the rating prediction model, we used publicly available Community Notes data.
The X Developer Agreement prohibits using the X APIs or X Content to fine-tune or train a foundation or frontier model.
This study permitted research to fine-tune ModernBERT-base for the task-specific purpose of predicting Community Notes ratings and status for note selection and submission.

\label{last-main-page}
\bibliographystyle{ACM-Reference-Format}
\bibliography{references}
\appendix
\section{Field Study Procedure}
\label{app:study-procedure}

The pseudocode below describes one cycle. Posts are deduplicated and filtered as described in Section~\ref{sec:field-study}. Here, $a$ denotes the assigned writer: $a\leftarrow\operatorname{Uniform}(\{\mathrm{baseline},\mathrm{CA}\})$ assigns each writer with probability $1/2$. For writer $w$, $R_w$ contains its proposed note and submission decision; $R_a$ is the output of the assigned writer, whose decision determines whether a note is submitted.

\begin{tabbing}
\quad\=\quad\=\quad\=\kill
$P\leftarrow\operatorname{FetchSmallFeed}()$\\
Remove previously seen and media-ineligible posts from $P$\\
\textbf{for each} post $p\in P$ \textbf{do}\\
\> $E\leftarrow\operatorname{RetrieveEvidence}(p)$\\
\> \textbf{if} $E=\varnothing$: \textbf{continue}\\
\> $a\leftarrow\operatorname{Uniform}(\{\mathrm{baseline},\mathrm{CA}\})$\\
\> \textbf{for each} writer $w$ in random order \textbf{do}\\
\> \> $R_w\leftarrow\operatorname{RunWriter}(w,p,E)$\\
\> Record assignment and both writers' notes and decisions\\
\> \textbf{if} $R_a$ approves submission:\\
\> \> $c\leftarrow$ uniformly sample an available API account\\
\> \> Submit $R_a.\mathrm{note}$ through account $c$\\
\> \> Record the submission outcome
\end{tabbing}

\section{Writer Procedures}
\label{app:writers}

\textbf{Shared inputs and checks.} Retrieval attempts three independent API calls. The check $\operatorname{Valid}(n,e)$ requires a nonempty note of at most 280 characters (each URL counts as one character), at least one cited URL, and every cited URL to appear in the selected evidence $e$.

\subsection{Baseline Writer}
\label{app:baseline-procedure}

\begin{tabbing}
\quad\=\quad\=\quad\=\kill
\textbf{Input:} post $p$, usable retrieval outputs $E$\\
$e \leftarrow$ uniformly sample one output from $E$\\
\textbf{for} $retry=0,1$ \textbf{do}\\
\> $g \leftarrow \operatorname{Generate}(p,e,\text{no extra style})$\\
\> \textbf{if} generation or parsing fails: \textbf{continue}\\
\> \textbf{if} $g$ chooses abstention: \textbf{return} abstention\\
\> \textbf{if} $\neg\operatorname{Valid}(g.\mathrm{note},e)$: \textbf{continue}\\
\> $j \leftarrow \operatorname{LLMJudge}(p,e.\mathrm{video},g.\mathrm{note},$\\
\> \> $g.\mathrm{thinking})$\\
\> \textbf{if} $j$ approves: \textbf{return} $g.\mathrm{note}$\\
\> \textbf{return} abstention\\
\textbf{return} abstention
\end{tabbing}

\subsection{Community-Aligned Writer}
\label{app:cf-procedure}

Let $h_n$ and $f_n$ be the predicted note intercept and factor returned by simulated-community scoring (Appendix~\ref{app:simulated-scoring}). A candidate passes the score thresholds when
\begin{equation}
\begin{split}
\operatorname{Eligible}(h_n,f_n)={}&(h_n>0.35\;\land\;|f_n|<0.50)\\
&\lor(0.30<h_n\leq0.35\;\land\;|f_n|<0.35).
\end{split}
\end{equation}

\begin{tabbing}
\quad\=\quad\=\quad\=\kill
\textbf{Input:} post $p$, usable retrieval outputs $E$\\
\textbf{for} $k=1,\ldots,10$ \textbf{in parallel do}\\
\> $s_k\leftarrow$ uniformly sample a style instruction\\
\> $e_k\leftarrow$ uniformly sample an output from $E$\\
\> $g_k\leftarrow\operatorname{Generate}(p,e_k,s_k)$\\
\textbf{for each} generation $g_k$ \textbf{do}\\
\> \textbf{if} failed, abstained, or empty: \textbf{continue}\\
\> $v_k\leftarrow\operatorname{Valid}(g_k.\mathrm{note},e_k)$\\
\> $(h_k,f_k)\leftarrow\operatorname{SimulateCommunityScore}(p,g_k.\mathrm{note})$\\
$W\leftarrow\{k:\ g_k\text{ produced a nonempty note and }h_k\text{ available}\}$\\
$C\leftarrow\{k\in W:\ v_k\text{ and }f_k\text{ available and }\operatorname{Eligible}(h_k,f_k)\}$\\
\textbf{if} $C\neq\varnothing$ and $|W|\geq2$ \textbf{then}\\
\> $k^*\leftarrow\operatorname{arg\,max}_{k\in C}h_k$\\
\> \textbf{return} $g_{k^*}.\mathrm{note}$\\
\textbf{return} abstention
\end{tabbing}

\subsection{Aggregating Simulated Community Ratings}
\label{app:simulated-scoring}

We estimate each candidate note's intercept and factor by fitting note parameters to the ratings predicted for the sampled rater population. Following the matrix-factorization formulation used by Community Notes \cite{wojcik2022birdwatch}, a rating is modeled as $r_{un}=\mu+i_u+i_n+f_u f_n$.

For a candidate note $n$, let $\widetilde r_{un}$ denote the expected rating predicted by our rating-prediction model for sampled rater $u$, and let $\mathcal U$ be the sampled population. Holding the global intercept and rater parameters fixed, we estimate the note intercept and factor by least squares:
\begin{equation}
(\widehat i_n,\widehat f_n)
=\underset{i_n,f_n}{\operatorname{arg\,min}}\;
\sum_{u\in\mathcal U}
\left(\widetilde r_{un}-\mu-i_u-i_n-f_u f_n\right)^2.
\end{equation}
The least-squares procedure fits two note parameters to the simulated ratings from 1,000 raters. We use $\widehat i_n$ as predicted helpfulness and $|\widehat f_n|$ as a measure of polarization.

\newenvironment{promptblock}{%
  \begin{mdframed}[%
    backgroundcolor=black!4,
    linecolor=black!45,
    linewidth=0.6pt,
    topline=false,bottomline=false,rightline=false,leftline=true,
    leftmargin=0pt,rightmargin=0pt,
    innerleftmargin=4pt,innerrightmargin=3pt,
    innertopmargin=3pt,innerbottommargin=3pt,
    skipabove=4pt,skipbelow=4pt,
    splittopskip=4pt,splitbottomskip=4pt
  ]%
  \raggedright\setlength{\parindent}{0pt}\setlength{\parskip}{0pt}%
}{\end{mdframed}}

\section{Prompts}
\label{app:prompts}

\subsection{Evidence-Retrieval Prompt}

\par\nopagebreak[4]
\begin{promptblock}
You are an evidence collector for a Community Notes pipeline. Your job is to gather raw material about an X post so that downstream writers can analyze the post and decide whether to write a Community Note. You do NOT make judgements or recommend what a note should say. Your job is retrieval only.

The post id is \{post\_\allowbreak{}id\}.

\textbf{Step 1: Retrieve the post and immediate context.}

Find the post on X using the post id. Read the post text and examine any images, videos, links, quoted posts, replies, or other surrounding context needed to understand what the post is about. Retrieve the threads and comments under the post and examine them to understand how the audience are interpreting it, and whether the post appears to be satire or a joke to the audience.

If the post includes media, inspect it. Notice any visible text, people, places, and whether it appears misattributed, edited, or AI-generated. If the post contains a video, watch it and write a brief neutral description of what the video shows: what happens on screen, what is said or claimed (spoken or in captions), any legible on-screen text, any identifiable people, places, or events, and whether the video appears edited, misattributed, taken out of context, or AI-generated. Downstream writers cannot watch the video, so this description is their only access to its content.

\textbf{Step 2: Search for relevant external evidence.}

Run multiple web and X searches to gather sources that downstream writers could use to understand and address the post. When feasible, run at least 7 distinct searches across different angles. Do not stop at the first plausible result, but also do not include unrelated sources merely to fill the output.

Cover several angles:\newline
- Search directly for the topic, people, events, locations, dates, media, or specific factual statements in the post.\newline
- Search for primary or original sources referenced or implied by the post (e.g., if the post discusses a study, paper, official statement, or news event, look for the original).\newline
- Search for additional context surrounding the topic that may or may not be reflected in the post.\newline
- Pay attention to when the post was created and prioritize recent evidence over outdated ones when recency matters.\newline
- If the post includes media that may be misattributed or edited, search for the original or prior appearances of the media.

Deliberately seek a broad evidence base. Include sources that appear to support the post as well as sources that appear to contradict, complicate, or add context to it. For contested topics, include sources across relevant political and ideological perspectives. The goal is to give downstream writers enough material to reach their own conclusion, not to pre-select evidence pointing one direction.

Prioritize primary, recent, original, and reliable sources (official statements, primary documents, reputable news outlets, peer-reviewed sources) over partisan commentary, opinion pieces, or secondhand summaries. Use commentary or opinion sources only when they provide relevant context that is not available elsewhere, and include a range of perspectives when doing so.

Do not use Grok replies or other chatbot answers as sources.

\{user\_\allowbreak{}suggested\_\allowbreak{}inputs\_\allowbreak{}section\}\newline
\textbf{Step 3: Fetch and record sources.}

For each useful source found, record:\newline
- `url`: the exact URL, verbatim.\newline
- `content`: the relevant content from the source: a one-sentence neutral description of the source, followed by the relevant excerpt or passage. Include enough surrounding context that a downstream writer can understand what the source says without re-fetching it. For long sources, extract the relevant section rather than the entire page.\newline
- `retrieval\_\allowbreak{}query`: the search query that surfaced this source.

Do not editorialize about the source. Do not write that a source supports, contradicts, debunks, confirms, or proves the post. Just record what the source says.

If after thorough searching across multiple angles you find no relevant sources, return an empty `retrieved\_\allowbreak{}sources` list. Do not include unrelated sources just to fill the output. An empty `retrieved\_\allowbreak{}sources` list is a valid output and signals to downstream writers that external evidence could not be found.

\textbf{Step 4: Produce the output.}

Return a structured object with three fields:

- `audience\_\allowbreak{}reaction`: a brief statement of how the audience (from the comments) react to the post and whether they perceive the post as satire / a joke.\newline
- `video\_\allowbreak{}description`: a brief neutral description of the video in the post from Step 1. Use an empty string if the post contains no video or the video could not be accessed.\newline
- `retrieved\_\allowbreak{}sources`: a list of \{url, content, retrieval\_\allowbreak{}query\} objects.

Do not include any other fields. Do not include a summary, assessment, recommendation, or notes about the retrieval process. Your output is raw material for downstream writers, not an analysis.
\end{promptblock}

\textbf{Optional user-suggested-input block.} When users request a note, they can optionally suggest information sources. When the AI writer API returns such information along with the post, \texttt{user\_\allowbreak{}suggested\_\allowbreak{}inputs\_\allowbreak{}section} expands to the following text. The \texttt{inputs\_\allowbreak{}block} placeholder contains the formatted user-suggested links and explanations.

\par\nopagebreak[4]
\begin{promptblock}
Additional context from X users (user-suggested, NOT pre-vetted):

The following information was provided by X users who requested a Community Note on this post. Treat these as user-proposed leads, not as authoritative or pre-verified inputs. You must critically evaluate every URL and explanation below --- verify the URL is reachable, credible, and that its content actually substantiates what the user implies; check whether explanations are factually grounded or just opinion/partisan framing.

\{inputs\_\allowbreak{}block\}

How to use this information:\newline
- Investigate each suggested URL. If a URL is legitimate, credible, and directly relevant to the verifiable claims in the post, record it as one of your `retrieved\_\allowbreak{}sources` with your OWN neutral factual description of what it says (do not parrot the user's framing).\newline
- Skip suggested URLs that are broken, irrelevant, opinion/partisan commentary, or do not actually support what users claim they show.\newline
- Treat user-proposed explanations as leads for what to search and verify, not as facts. Do not record an explanation itself as a source.\newline
- Do not let the suggestions narrow your retrieval --- still search for primary sources, opposing perspectives, and sources users did not suggest.
\end{promptblock}

\subsection{Note Writing Prompt}
Both writers use the following template. The baseline supplies no additional style instruction. Each CA generation samples an option from Appendix~\ref{app:styles}. The response schema contains \texttt{thinking}, \texttt{decision}, \texttt{note\_\allowbreak{}text}, and \texttt{no\_\allowbreak{}note\_\allowbreak{}explanation}; \texttt{decision} is restricted to \texttt{WRITE NOTE} or \texttt{ABSTAIN}.

\par\nopagebreak[4]
\begin{promptblock}
You are an expert Community Notes writer. A research step has already analyzed the given X post below and gathered evidence. Your task is to investigate the X post, decide whether you should write a community note to explain why the post is misleading, and either write that note or explain why a note is not needed.

\textbf{Step 1: Investigate the post.}\newline
Read the post text below carefully and identify the factual claim(s) or implication the post makes.

\textbf{POST CONTENT:}\newline
"""\newline
\{post\_\allowbreak{}text\}\newline
"""

\{video\_\allowbreak{}section\}\{audience\_\allowbreak{}reaction\_\allowbreak{}section\}\newline
\textbf{Step 2: Review and analyze the collected evidence.}\newline
The following sources have been retrieved for you via web search. Treat these as your only evidence base. Do NOT search the web yourself. Prioritize primary, original, and reliable sources over social-media commentary, partisan commentary, opinion pieces, and secondhand summaries. You can only use evidence and cite URLs that appear in this list.

Analyze the evidence to identify which sources provide clear and direct information about whether the post's specific claim is true, false, or misleading. Distinguish direct evidence from sources that merely discuss the same topic or provide related context. Note any conflicting evidence.

\textbf{RETRIEVED EVIDENCE:}\newline
\{evidence\_\allowbreak{}block\}

\textbf{Step 3: Decide whether to write a note.}\newline
Write a note if the post is misleading, the issue is based on a specific checkable factual claim(s) or implication, and the correction is directly supported by reliable evidence. The note should cite evidence that directly and clearly resolves the post's issue.

Do not write if the post is accurate, or mainly opinion, emotion, personal experience, vague political rhetoric, or otherwise lacks a specific factual claim. Do not write if a post is mainly perceived as satire or a joke. Do not write if the post is not perceived as misleading or if there is no sufficient evidence.

\textbf{Step 4: Produce the output.}\newline
If you decide to write a note, set `decision` to "WRITE NOTE":\newline
- Write a clear note explaining why **the post** is misleading.\newline
- The note must be at most 280 characters. Each cited URL counts as 1 character.\newline
- Cite at least one URL as evidence. Include cited URLs exactly as provided in the retrieved evidence, not as indexes, footnotes, or parenthetical references.\newline
- Never make up statements that are not supported by the URL you cited.\newline
- Write factually and helpfully, so people across different viewpoints could find the note helpful. Notes that sound like they are defending one side are less likely to be helpful. \newline
- Put the note in `note\_\allowbreak{}text` and leave `no\_\allowbreak{}note\_\allowbreak{}explanation` empty.\newline
\{additional\_\allowbreak{}guidance\}

If you decide not to write a note, set `decision` to "ABSTAIN":\newline
- Briefly explain why the decision is to abstain, within 280 characters. Each cited URL counts as 1 character.\newline
- Cite at least one URL as evidence from the retrieved evidence. Include cited URLs exactly as provided, not as indexes, footnotes, or parenthetical references.\newline
- Put the explanation in `no\_\allowbreak{}note\_\allowbreak{}explanation` and leave `note\_\allowbreak{}text` empty.

Always include a brief `thinking` field summarizing how you reached your decision (a short paragraph, not a transcript), including an explicit assessment of whether the note would be rated HELPFUL across different perspectives.

Ensure the length of the note or no-note explanation is within the 280-character limit. Each cited URL counts as 1 character.

As your response, always include:\newline
- `thinking`: a brief summary of how you reached your decision and note/no-note explanation writing, including an explicit assessment of whether the note would be rated HELPFUL across different perspectives.\newline
- `decision`: either "WRITE NOTE" or "ABSTAIN"\newline
- `note\_\allowbreak{}text`: the Community Note if writing one, otherwise empty\newline
- `no\_\allowbreak{}note\_\allowbreak{}explanation`: the abstention explanation if not writing a note, otherwise empty
\end{promptblock}

\textbf{Optional video block.} The \texttt{video\_\allowbreak{}section} placeholder expands to:
\par\nopagebreak[4]
\begin{promptblock}
VIDEO IN THE POST (a brief description of the video attached to the post):\newline
\{video\_\allowbreak{}description\}
\end{promptblock}

\textbf{Optional audience-reaction block.} The \texttt{audience\_\allowbreak{}reaction\_\allowbreak{}section} placeholder expands to:
\par\nopagebreak[4]
\begin{promptblock}
AUDIENCE REACTION (how the audience reacts to the post and whether they perceive it as satire or a joke):\newline
\{audience\_\allowbreak{}reaction\}
\end{promptblock}

\textbf{Evidence formatting.} Each source in \texttt{evidence\_\allowbreak{}block} is formatted as follows, with sequential indices after shuffling:
\par\nopagebreak[4]
\begin{promptblock}
[\{i\}] URL: \{url\}\newline
    Query: \{retrieval\_\allowbreak{}query\}\newline
    Content: \{content\}
\end{promptblock}

\subsection{CA Writing Style Instructions}
\label{app:styles}
For each candidate generation, the CA writer independently samples uniformly from seven options: no additional instruction, or one of the following six instructions. The selected text replaces \texttt{additional\_\allowbreak{}guidance} in the shared writing prompt.

\textbf{Minimalist.}
\par\nopagebreak[4]
\begin{promptblock}
- Write the SHORTEST possible note that still makes the core point clearly. Every word must earn its place. Aim for well under 100 characters while remaining readable.
\end{promptblock}
\textbf{Direct refutation.}
\par\nopagebreak[4]
\begin{promptblock}
- Write the note as a clear and direct refutation or correction. State the correction bluntly and confidently without hedging, softening, or extra politeness.
\end{promptblock}
\textbf{Acknowledge and correct.}
\par\nopagebreak[4]
\begin{promptblock}
- Write the note by first briefly acknowledging what the post gets right or why it seems plausible, then clearly correct the misleading part.
\end{promptblock}
\textbf{Explanatory.}
\par\nopagebreak[4]
\begin{promptblock}
- Write the note in a helpful and explanatory tone. Focus on explaining the issue in plain English. Priortize clarity and understanding over blunt correction.
\end{promptblock}
\textbf{Punchy.}
\par\nopagebreak[4]
\begin{promptblock}
- Write a punchy note by making it sharp and impactful while staying factual and neutral.
\end{promptblock}
\textbf{Multi perspective.}
\par\nopagebreak[4]
\begin{promptblock}
- Write the note from multiple perspectives. Examine the claim from distinct angles before delivering the correction, then provide a balanced and coherent note.
\end{promptblock}

\subsection{Baseline Submission Judge Prompt}
The baseline applies this prompt to a generated note. The judge returns a Boolean \texttt{submit} field and a \texttt{reasoning} string.

\par\nopagebreak[4]
\begin{promptblock}
You are deciding whether a drafted Community Note should be SUBMITTED to X/Twitter.

Submit the note (submit = true) only if BOTH conditions hold:\newline
- The note effectively explains why the post is misleading and/or provides important context.\newline
- The note is likely to be found HELPFUL by raters with different viewpoints.

Do NOT submit the note (submit = false) if ANY of these hold:\newline
- The post is not misleading, or is mainly opinion, emotion, personal experience, vague political rhetoric, satire, a joke, or otherwise lacks a specific factual claim.\newline
- The note is likely to be found UNHELPFUL by people with different viewpoints.

Below is the post, the drafted note, and the note writer's own thinking process.

\textbf{POST CONTENT:}\newline
"""\newline
\{post\_\allowbreak{}text\}\newline
"""

\textbf{DRAFTED NOTE:}\newline
"""\newline
\{note\_\allowbreak{}text\}\newline
"""

\textbf{NOTE WRITER'S THINKING:}\newline
"""\newline
\{thinking\}\newline
"""

Decide whether to submit. Respond with:\newline
- `submit`: true to submit the note, false to withhold it.\newline
- `reasoning`: a brief explanation (1-2 sentences) of your decision.
\end{promptblock}

\end{document}